\documentclass{article}

\usepackage[final,main]{neurips_2026}
\renewcommand{\acksection}{\section*{Acknowledgments}}  

\usepackage[utf8]{inputenc}
\usepackage[T1]{fontenc}
\usepackage{url}
\usepackage{booktabs}
\usepackage{amsfonts}
\usepackage{amsmath}
\usepackage{nicefrac}
\usepackage{microtype}
\usepackage{xcolor}
\usepackage{graphicx}
\usepackage{multirow}
\usepackage{listings}
\usepackage{enumitem}
\usepackage{pifont}
\usepackage{fontawesome5}
\usepackage{algorithm}
\usepackage{algorithmic}
\usepackage{tcolorbox}
\tcbuselibrary{skins, breakable}
\usepackage{arydshln}  
\usepackage{colortbl}
\usepackage{tikz}
\usetikzlibrary{positioning,arrows.meta,calc,shadows,decorations.pathreplacing}
\usepackage{hyperref}
\hypersetup{colorlinks=true, linkcolor=black, citecolor=black, urlcolor=black,
  pdftitle={PhysAgentGym: Physical-Law Verifiers for Training Small Code-Reasoning Agents},
  pdfauthor={Lama Moukheiber}}
\definecolor{headgrey}{gray}{0.9}  
\definecolor{rgreen}{HTML}{1E9E4A}  
\definecolor{matchblue}{RGB}{40, 90, 180}
\definecolor{failred}{RGB}{200, 50, 50}
\newcommand{\cmark}{\textcolor{green!55!black}{\ding{51}}}
\newcommand{\xmark}{\textcolor{red!60!black}{\ding{55}}}
\definecolor{promptbg}{gray}{0.96}
\definecolor{promptframe}{gray}{0.55}
\newcommand{\repourl}{\url{https://github.com/lamawmouk/PhysAgentGym}}

\title{PhysAgentGym: Physical-Law Verifiers for Training Small Code-Reasoning Agents}

\author{%
  Lama Moukheiber \\
  Georgia Institute of Technology \\
  \texttt{lmoukheiber3@gatech.edu} \\[6pt]
  \faGlobe\ Project page: \href{https://lamawmouk.github.io/PhysAgentGym/}{\texttt{lamawmouk.github.io/PhysAgentGym}} \\
  \faGithub\ Code: \href{https://github.com/lamawmouk/PhysAgentGym}{\texttt{github.com/lamawmouk/PhysAgentGym}}
}

\begin{document}

\maketitle

\begin{abstract}
Code-reasoning agents trained from rollouts rely on verifiers, such as
expert annotation, hand-written unit tests, or learned reward models, each
of which needs human effort for every new domain. However, in domains
governed by closed-form physical laws, whether the laws themselves can
serve as automatic verifiers remains unclear. We propose \textbf{PhysAgentGym}, an agentic
code-execution gym for classical mechanics of point masses, in which a language
model writes a Python program that simulates a physics scenario and a
rule-based verifier compiles natural-language standards into checks on the
emitted trajectory. The scores are annotation-free, since physical
laws supply the ground truth and neither the agent nor the verifier reads
the exact solution, and an audit against these withheld solutions shows that
every highly scored test trajectory from Claude Sonnet~4.5, Claude Opus~4.8,
GPT-5, and our trained 7B model matches its exact solution. Fine-tuning
Qwen2.5-Coder on Claude Sonnet~4.5 rollouts selected by the verifier brings the 7B model statistically on par with Sonnet~4.5 and
GPT-5. It matches Sonnet~4.5 on held-out Circular Motion and comes close on
held-out Damping, a phenomenon absent from training. Frontier models
already reach the highest score the verifier gives in practice, but on
harder composite tasks with drag, orbits, and driven and coupled
oscillators, where the exact solution earns nearly the full score, the
verifier separates correct from wrong physics and Claude Opus~4.8 scores
measurably above Sonnet~4.5.
\end{abstract}

\definecolor{tzink}{HTML}{212529}
\definecolor{tzorange}{HTML}{F08C00}\colorlet{tzorangefill}{tzorange!10}
\definecolor{tzblue}{HTML}{1C7ED6}\colorlet{tzbluefill}{tzblue!10}
\colorlet{tzbluelight}{tzblue!40}
\definecolor{tzgreen}{HTML}{2B8A3E}\colorlet{tzgreenfill}{tzgreen!8}
\definecolor{tzpurple}{HTML}{7A5BA8}\colorlet{tzpurplefill}{tzpurple!10}
\colorlet{tzpurplebar}{tzpurple!55}
\definecolor{tzgrey}{HTML}{ADB5BD}
\providecommand{\tzstep}[4]{%
  \fill[#2, rounded corners=4pt,
        drop shadow={shadow xshift=0.6pt, shadow yshift=-0.8pt, opacity=0.22}]
    (0,0.3) rectangle (3.25,3.2);
  \fill[#1, rounded corners=4pt] (0,2.8) rectangle (3.25,3.2);
  \fill[#1] (0,2.8) rectangle (3.25,3.0);
  \draw[#1, line width=0.8pt, rounded corners=4pt] (0,0.3) rectangle (3.25,3.2);
  \node[circle, fill=white, text=#1, inner sep=0pt, minimum size=0.27cm,
        font=\sffamily\fontsize{6}{6}\selectfont\bfseries] at (0.24,3.0) {#4};
  \node[font=\sffamily\scriptsize\bfseries, text=white, anchor=west, inner sep=0pt] at (0.43,3.0) {#3};%
}
\begin{figure}[H]
\centering
\begin{tikzpicture}[
  x=1cm, y=1cm,
  font=\sffamily\fontsize{6.5}{7.8}\selectfont, text=tzink,
  note/.style={font=\sffamily\fontsize{6.5}{7.8}\selectfont\itshape, text=tzink, inner sep=0pt},
  num/.style={font=\sffamily\fontsize{5.5}{6}\selectfont\bfseries, inner sep=0.5pt},
  flow/.style={-{Stealth[length=1.8mm,width=1.6mm]}, line width=1.1pt, draw=#1},
  flow/.default=tzink,
]
\begin{scope}[shift={(0,0)}]
\tzstep{tzorange}{tzorangefill}{Scenario}{1}
\fill[tzorange!35] (0.6,0.95) rectangle (1.02,1.47);
\draw[tzorange, line width=0.8pt] (0.45,0.95) -- (2.85,0.95);
\foreach \x in {0.55,0.73,...,2.8} \draw[tzorange, line width=0.4pt] (\x,0.95) -- (\x-0.1,0.84);
\fill[tzorange] (0.81,1.6) circle (0.12);
\draw[flow, line width=0.8pt] (0.9,1.7) -- (1.5,2.42) node[right=0pt] {$v_0$};
\draw[flow, line width=0.8pt] (2.45,2.5) -- (2.45,1.88) node[below=0pt] {$g$};
\node[note] at (1.625,0.6) {text + initial state};
\end{scope}

\begin{scope}[shift={(3.55,0)}]
\tzstep{tzblue}{tzbluefill}{LLM agent}{2}
\draw[tzblue!60, line width=0.6pt, rounded corners=2pt, fill=white] (0.17,1.3) rectangle (1.0,2.45);
\foreach \cx in {0.27,0.37,0.47} \fill[tzblue!45] (\cx,2.33) circle (0.03);
\foreach \y/\x/\len/\c in {2.1/0.27/0.58/tzblue, 1.9/0.37/0.4/tzbluelight,
                          1.7/0.37/0.52/tzblue, 1.5/0.27/0.34/tzbluelight}
  \draw[\c, line width=1.5pt, line cap=round] (\x,\y) -- (\x+\len,\y);
\draw[flow=tzblue, line width=0.7pt] (1.08,1.85) -- (1.32,1.85);
\begin{scope}[shift={(1.42,1.12)}, xscale=0.062, yscale=0.064]
  \draw[tzgrey, line width=0.5pt, -{Latex[length=2.5pt]}] (0,0) -- (28,0);
  \draw[tzgrey, line width=0.5pt, -{Latex[length=2.5pt]}] (0,0) -- (0,20);
  \draw[tzblue, line width=1.3pt, domain=0:3.503, samples=60, smooth]
    plot ({7.34*\x}, {4.31 + 15.95*\x - 4.905*\x*\x});
\end{scope}
\node[note, font=\sffamily\fontsize{6.5}{7.8}\selectfont\bfseries] at (1.625,0.77) {ReAct loop, up to 6 tries};
\node[note] at (1.625,0.52) {writes and runs code};
\end{scope}

\begin{scope}[shift={(7.1,0)}]
\tzstep{tzgreen}{tzgreenfill}{Physical-law verifier}{3}
\node[note, anchor=north west] at (0.17,2.68) {no answer key};
\foreach \i/\law/\sc/\val in {0/parabola/1.000/1.00, 1/gravity/0.897/0.90,
                              2/apex/1.000/1.00, 3/energy/0.875/0.88} {
  \pgfmathsetmacro{\yy}{2.24-0.31*\i}
  \node[text=tzgreen, inner sep=0pt] at (0.27,\yy) {\ding{51}};
  \node[anchor=west, inner sep=0pt] at (0.43,\yy) {\law};
  \fill[white] (1.5,\yy-0.07) rectangle (2.4,\yy+0.07);
  \fill[tzgreen] (1.5,\yy-0.07) rectangle ({1.5+0.9*\sc},\yy+0.07);
  \draw[tzgreen, line width=0.4pt] (1.5,\yy-0.07) rectangle (2.4,\yy+0.07);
  \node[anchor=west, inner sep=0pt] at (2.48,\yy) {\val};
}
\draw[tzgreen, line width=0.5pt] (0.17,1.0) -- (3.08,1.0);
\node[anchor=west, inner sep=0pt, font=\sffamily\scriptsize\bfseries] at (0.17,0.66) {score $\bar\pi = 0.94$};
\end{scope}

\begin{scope}[shift={(10.65,0)}]
\tzstep{tzpurple}{white}{Small models, trained}{4}
\fill[tzgrey] (0.17,2.55) rectangle (0.3,2.65);
\node[anchor=west, inner sep=0pt] at (0.35,2.6) {zero-shot};
\fill[tzpurplebar] (1.45,2.55) rectangle (1.58,2.65);
\node[anchor=west, inner sep=0pt] at (1.63,2.6) {trained};
\pgfmathsetmacro{\base}{0.85}\pgfmathsetmacro{\hgt}{1.4}
\draw[tzorange, line width=0.9pt, dash pattern=on 2.5pt off 1.5pt]
  (0.17,{\base+0.944*\hgt}) -- (3.08,{\base+0.944*\hgt});
\node[anchor=south west, inner sep=1pt, font=\sffamily\fontsize{6}{7}\selectfont\itshape]
  at (0.17,{\base+0.944*\hgt}) {frontier 0.94};
\foreach \c/\lab/\zs/\sft/\sftl in {0.66/1.5B/0.000/0.702/.70,
                                    1.62/3B/0.011/0.888/.89,
                                    2.58/7B/0.668/0.942/.94} {
  \fill[tzgrey] (\c-0.32,\base) rectangle (\c-0.02,{\base+\zs*\hgt});
  \fill[tzpurplebar] (\c+0.02,\base) rectangle (\c+0.32,{\base+\sft*\hgt});
  \node[num, anchor=north, text=tzink] at (\c+0.17,{\base+\sft*\hgt-0.05}) {\sftl};
  \node[anchor=north, inner sep=0pt] at (\c,\base-0.08) {\lab};
}
\node[num, anchor=south] at (0.49,\base) {.00};
\node[num, anchor=south] at (1.45,{\base+0.011*\hgt}) {.01};
\node[num, anchor=north] at (2.41,{\base+0.668*\hgt-0.05}) {.67};
\draw[tzgrey, line width=0.6pt] (0.17,\base) -- (3.08,\base);
\end{scope}

\draw[flow] (3.27,1.75) -- (3.53,1.75);
\draw[flow] (6.82,1.75) -- (7.08,1.75);
\draw[flow] (10.37,1.75) -- (10.63,1.75);
\draw[flow=tzgreen, rounded corners=5pt] (8.725,3.22) -- (8.725,3.62) -- (5.175,3.62) -- (5.175,3.22);
\node[note, fill=white, inner sep=1.5pt] at (6.95,3.62) {per-law feedback, then refine};
\end{tikzpicture}
\caption{PhysAgentGym verifies with physical laws instead of expert labels,
unit tests, or reward models. An LLM agent writes code that simulates a
scenario, the laws score its trajectory with no answer key, and fine-tuning
on the verified rollouts brings a 7B model to the frontier.}
\label{fig:teaser}
\end{figure}
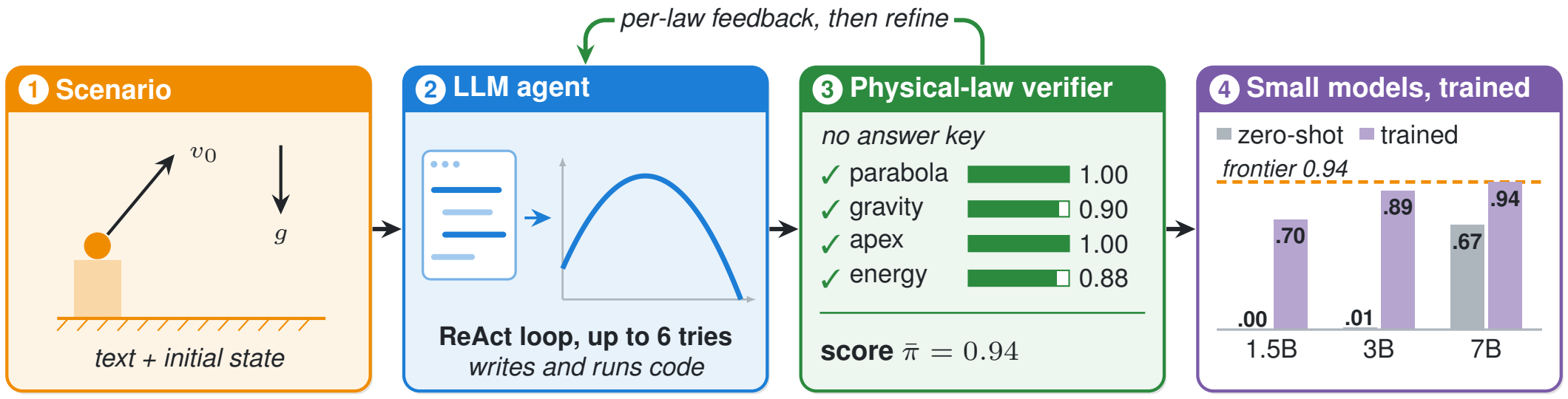

\section{Introduction}
\label{sec:intro}

Reinforcement learning with verifiable rewards
\citep{guo2025deepseek, shao2024deepseekmath} has improved
the multi-step reasoning of large language models, but progress is limited
by the supply of reliable verifiers
\citep{cobbe2021training, lightman2023let, uesato2022solving} and of the
question--answer pairs they certify. The empirical sciences show this
shortage: mathematics has abundant verifiable question--answer
pairs, but physics and chemistry lack
comparable large-scale datasets \citep{prabhudesai2026solving}. Agentic
coding environments, a natural setting for models that reason by writing
simulations, typically certify correctness with expert annotation
\citep{shi2025medagentgym}, hand-written unit tests
\citep{jimenez2024swebench, chen2021evaluating}, or learned reward models
\citep{ouyang2022rlhf}. Each of these requires human effort that grows
with every new task or domain.

For agents that write physics simulations, much of this verification can
come for free: where correctness
is governed by closed-form laws, the laws themselves can serve as the
verifier. Kinematic constraints, conservation principles, and geometric
invariants of motion, such as gravity-like acceleration, parabolic flight,
energy conservation, constant-radius rotation, and amplitude decay, can each
be written as a deterministic check that maps an agent-emitted trajectory to
a score in $[0,1]$. When an agent writes code that simulates a physical
scenario, verification reduces to running these checks on the resulting
trajectory, which we call \emph{annotation-free verification}. Each task
instance still carries an authored scenario, natural-language standards,
and an exact solution, which is used only to validate the task generator
and to audit the verifier and is never given to the agent or the verifier.

In this work, we seek to understand whether physical laws can score an
agent's simulation without annotation, whether these scores reflect correct
physics, and whether they can train small models. To this end, we propose
\textbf{PhysAgentGym} (Figure~\ref{fig:teaser}), an agentic
code-execution gym built on this idea. It has three components
(Figure~\ref{fig:overview}): (1) physics tasks, each a scenario with
natural-language standards the motion must obey; (2) an agent loop in
which a language model writes a Python program that simulates the scenario
and refines its code over up to six steps; and (3) a verifier that compiles
each standard into an executable check on the emitted trajectory. The main
benchmark covers \emph{single-body classical mechanics}, where each
standard can be checked against a textbook law. It contains
1{,}320 procedurally generated instances (1{,}200 train, 120 test) across
four subcategories (potential--kinetic energy exchange, linear motion,
circular motion, and damping), ten regimes, and 30 distinct
standards.

Training on rollouts selected by the verifier brings a 7B open model on par
with frontier models, and an audit against the withheld exact solutions
shows that high scores from these models reflect correct physics. The points
frontier models lose come from the verifier's strictness, not physics errors:
even the exact solution scores about 0.94, so the four main subcategories do
not separate frontier models. Harder composite tasks, on which the exact
solution earns nearly the full score, separate them.

\paragraph{Contributions.} This work makes the following contributions:
\begin{itemize}[leftmargin=*,itemsep=1pt,topsep=2pt]
    \item \textbf{PhysAgentGym}, an agentic code-execution gym in which
    physical laws, compiled from natural-language standards into checks on the
    agent's trajectory, score each episode without human annotation. Audited
    against withheld exact solutions, every high-scoring episode of the
    frontier models and our trained 7B model is physically correct.
    \item \textbf{Training without human labels}: fine-tuning on rollouts
    selected by the verifier, with no unit tests or reward model, lifts
    Qwen2.5-Coder-7B from 0.668 to 0.942, statistically on par
    with Claude Sonnet~4.5 and GPT-5, and close to Sonnet~4.5 on Damping, a
    phenomenon absent from training.
    \item \textbf{Harder composite tasks} with drag, Kepler orbits, and driven
    and coupled oscillators, on which the exact solution scores about 0.99,
    wrong solutions we constructed score 0.76 or less, and Claude Opus~4.8
    scores measurably above Sonnet~4.5, while the two tie on the main tasks.
\end{itemize}

\section{Related Work}
\label{sec:related}

\begin{table}[t]
\caption{Comparison with physics and code benchmarks.
Phys: physical scenarios. Code: code as the action. Exec: executable
sandbox. Interact: multi-turn feedback. No human labels: no per-task
annotation. No answer key: no per-task reference answer at evaluation.
Train: training split provided. Of the benchmarks listed, only
PhysAgentGym has all seven properties.}
\label{tab:related}
\centering
\footnotesize
\setlength{\tabcolsep}{3pt}
\begin{tabular}{lcccccccrr}
\toprule
\rowcolor{headgrey}
Benchmark & Phys & Code & Exec & Interact & \shortstack{No human\\labels} & \shortstack{No answer\\key} & Train & \#Train & \#Test \\
\midrule
JEEBench \citep{arora2023jeebench}            & \cmark & \xmark & \xmark & \xmark & \xmark & \xmark & \xmark & --      & 515   \\
IPhO mechanics \citep{prabhudesai2026solving} & \cmark & \xmark & \xmark & \xmark & \xmark & \xmark & \xmark & --      & 77    \\
Sim2Reason \citep{prabhudesai2026solving}      & \cmark & \xmark & \xmark & \xmark & \cmark & \xmark & \cmark & --      & --    \\
HumanEval \citep{chen2021evaluating}           & \xmark & \cmark & \cmark & \xmark & \xmark & \xmark & \xmark & --      & 164   \\
SWE-bench \citep{jimenez2024swebench}          & \xmark & \cmark & \cmark & \cmark & \xmark & \xmark & \xmark & --      & 2{,}294 \\
\midrule
\rowcolor{rgreen!12}
\textbf{PhysAgentGym (ours)}                   & \cmark & \cmark & \cmark & \cmark & \cmark & \cmark & \cmark & 1{,}200 & 120   \\
\bottomrule
\end{tabular}
\end{table}

Table~\ref{tab:related} compares PhysAgentGym with prior physics and code
benchmarks on seven properties, and the paragraphs below discuss each line
of work.

\paragraph{Physics simulators and physics benchmarks.}
Sim2Reason \citep{prabhudesai2026solving} compiles scenes written in a
domain-specific language into MuJoCo \citep{todorov2012mujoco} simulations
and post-trains LLMs with reinforcement learning on numeric
question--answer pairs generated from them, improving zero-shot accuracy
on IPhO mechanics problems. It places the simulator on the data-generation
side and trains the model to answer in text, scored against a
simulator-derived answer. PhysAgentGym instead places code execution on
the agent's side and scores the emitted simulation with physical-law
checks. Because one method outputs a text answer and the other a
trajectory, neither metric applies directly to the other's output, and we
view the two as complementary. PaRS \citep{pars2025} uses physics-aware
rejection sampling to select reasoning traces for materials discovery, a
precedent for filtering training data by physical plausibility. Physics
and scientific-coding benchmarks such as JEEBench
\citep{arora2023jeebench}, PHYBench \citep{qiu2025phybench}, and SciCode
\citep{tian2024scicode} score answers or programs against reference solutions. SimuScene
\citep{wang2026simuscene} instead renders generated code to video and asks
a vision-language model verification questions about it. Our verifier
uses neither a reference trajectory nor a model as judge: it checks the
emitted trajectory against physical laws.

\paragraph{Code-centric agentic environments and execution feedback.}
PhysAgentGym follows the design of MedAgentGym \citep{shi2025medagentgym}:
the agent acts through JSON actions, its code runs in a
separate process, and episodes are collected in parallel for fine-tuning.
The difference is where correctness comes from: each MedAgentGym instance
carries a ground-truth output from a human-annotated source dataset or a
reference program, whereas ours is supplied by physical laws, at the price
of applying only where such laws exist. SWE-bench
\citep{jimenez2024swebench} and HumanEval \citep{chen2021evaluating} score
code by running per-task tests, and InterCode \citep{yang2023intercode},
CodeRL \citep{le2022coderl}, and RLEF \citep{gehring2025rlef} feed execution
results back to the model or use them for training; in each case,
correctness is defined by per-task tests or reference outputs. Our agent
loop follows ReAct \citep{yao2023react}, with code as the action
\citep{wang2024codeact} and refinement from feedback
\citep{madaan2023selfrefine}, and we fine-tune Qwen2.5-Coder-Instruct
models \citep{qwen25coder}.

\paragraph{Sources of training signal.}
STaR \citep{zelikman2022star} and rejection-sampling fine-tuning
\citep{yuan2023scaling} filter self-generated reasoning traces by gold
answers; we filter Sonnet~4.5's traces by physical-law checks instead. Learned
outcome and process reward models \citep{cobbe2021training,
lightman2023let} are trained on solutions labeled against gold final
answers or by human step-level annotation, and inherit the reward model's
errors. Rule-based rewards, such as the answer checks used to train
DeepSeek-R1 \citep{guo2025deepseek}, avoid these errors where correctness can
be computed, and PhysAgentGym brings this idea to physics, where the object
being checked is a simulated trajectory rather than a final answer. Other methods derive signal from the model itself: TTRL
\citep{zuo2025ttrl} needs no labels and rewards agreement with the model's
own majority vote, and VeriFree \citep{zhou2026verifree} needs no verifier
and rewards the model's likelihood of the reference answer. Our signal
instead comes from physical laws, so it does not depend on the model being
trained, but it exists only where those laws can be written down.

\section{PhysAgentGym}
\label{sec:method}

\definecolor{ftorange}{HTML}{F08C00}\definecolor{ftblue}{HTML}{1C7ED6}
\definecolor{ftgreen}{HTML}{2B8A3E}\definecolor{ftpurple}{HTML}{7A5BA8}
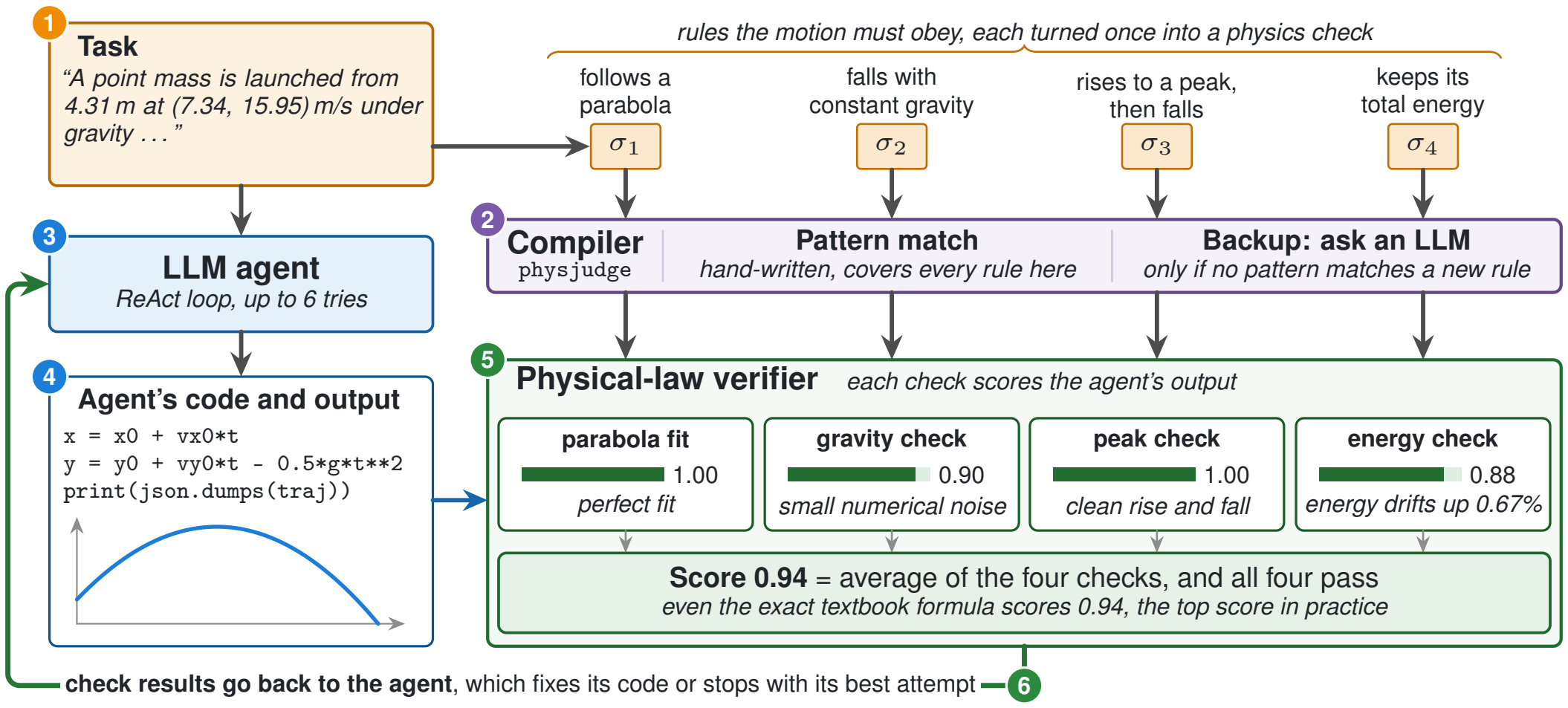
\begin{figure}[t]
\centering
\begin{tikzpicture}[
  x=0.975cm, y=1cm,
  font=\sffamily\scriptsize, text=tzink,
  >={Stealth[length=1.5mm,width=1.2mm]}, line cap=round,
  rec/.style={draw=#1!80!black, fill=#1!20, minimum width=0.62cm, minimum height=0.40cm,
              inner sep=0pt, line width=0.5pt, rounded corners=1pt},
  box/.style={draw=#1!75!black, fill=#1!12, rounded corners=2pt, line width=0.7pt},
  lane/.style={draw=#1!65!black, fill=white, rounded corners=2pt, line width=0.6pt},
  steplab/.style={align=center, font=\sffamily\tiny, anchor=south, inner sep=0.5pt},
  sub/.style={font=\sffamily\tiny\itshape, inner sep=0pt},
  flow/.style={->, line width=0.5pt, black!45},
  bold/.style={-{Stealth[length=2.2mm,width=1.9mm]}, line width=1.1pt, draw=#1},
  bold/.default=black!70,
]
\draw[box=ftorange] (0,0.1) rectangle (3.5,1.55);
\node[anchor=north west, inner sep=0pt] at (0.25,1.44) {\textbf{Task}};
\node[sub, anchor=north west, text width=3.2cm, align=left] at (0.12,1.15)
  {``A point mass is launched from 4.31\,m at (7.34, 15.95)\,m/s
   under gravity \dots''};
\foreach \c/\i/\lab in {5.26/1/{follows a\\parabola}, 7.69/2/{falls with\\constant gravity},
                        10.11/3/{rises to a peak,\\then falls}, 12.54/4/{keeps its\\total energy}} {
  \node[rec=ftorange] (s\i) at (\c,0.45) {$\sigma_{\i}$};
  \node[steplab] at (\c,0.68) {\lab};
}
\draw[bold] (3.5,0.45) -- (s1.west);
\draw[decorate, decoration={brace, amplitude=3pt}, line width=0.5pt, ftorange!80!black]
  (4.55,1.24) -- (13.25,1.24)
  node[midway, above=3pt, sub, text=tzink] {rules the motion must obey, each turned once into a physics check};

\draw[ftpurple!80!black, fill=ftpurple!8, rounded corners=2pt, line width=0.8pt] (4.0,-0.2) rectangle (13.8,-0.85);
\node[align=center] at (4.8,-0.525) {{\footnotesize\bfseries Compiler}\\[-2pt]{\ttfamily\tiny physjudge}};
\draw[ftpurple!35, line width=0.5pt] (5.6,-0.3) -- (5.6,-0.75);
\node[align=center] at (7.65,-0.525) {\textbf{Pattern match}\\[-1pt]\textit{\tiny hand-written, covers every rule here}};
\draw[ftpurple!35, line width=0.5pt] (9.7,-0.3) -- (9.7,-0.75);
\node[align=center] at (11.75,-0.525) {\textbf{Backup: ask an LLM}\\[-1pt]\textit{\tiny only if no pattern matches a new rule}};
\foreach \i in {1,...,4} \draw[bold] (s\i.south) -- (s\i.south |- 0,-0.2);

\draw[draw=ftgreen!80!black, fill=ftgreen!5, rounded corners=2pt, line width=0.8pt] (4.0,-1.45) rectangle (13.8,-4.0);
\node[anchor=west, inner sep=0pt] at (4.25,-1.64)
  {{\footnotesize\bfseries Physical-law verifier}\quad\textit{\tiny each check scores the agent's output}};
\foreach \c/\chk/\sc/\val/\why in {5.26/parabola fit/1.000/1.00/{perfect fit},
                                  7.69/gravity check/0.897/0.90/{small numerical noise},
                                  10.11/peak check/1.000/1.00/{clean rise and fall},
                                  12.54/energy check/0.875/0.88/{energy drifts up 0.67\%}} {
  \draw[lane=ftgreen] (\c-1.16,-1.97) rectangle (\c+1.16,-2.97);
  \node[font=\sffamily\tiny\bfseries, inner sep=0pt] at (\c,-2.17) {\chk};
  \fill[ftgreen!15] (\c-0.95,-2.53) rectangle (\c+0.35,-2.41);
  \fill[ftgreen!80!black] (\c-0.95,-2.53) rectangle ({\c-0.95+1.3*\sc},-2.41);
  \node[anchor=west, font=\sffamily\tiny, inner sep=0pt] at (\c+0.42,-2.47) {\val};
  \node[sub] at (\c,-2.75) {\why};
  \draw[bold] (\c,-0.85) -- (\c,-1.45);
  \draw[flow] (\c,-2.97) -- (\c,-3.17);
}
\draw[box=ftgreen] (4.1,-3.17) rectangle (13.7,-3.88);
\node[align=center] at (8.9,-3.525)
  {\textbf{Score 0.94} = average of the four checks, and all four pass\\[-1pt]
   \textit{\tiny even the exact textbook formula scores 0.94, the top score in practice}};

\draw[box=ftblue] (0,-0.35) rectangle (3.5,-1.2);
\node[align=center] at (1.75,-0.775) {{\footnotesize\bfseries LLM agent}\\[-1pt]\textit{\tiny ReAct loop, up to 6 tries}};
\draw[lane=ftblue] (0,-1.6) rectangle (3.5,-4.0);
\node[anchor=north west, inner sep=0pt] at (0.25,-1.7) {\textbf{Agent's code and output}};
\node[anchor=north west, align=left, inner sep=0pt, font=\ttfamily\tiny] at (0.12,-2.05)
  {x = x0 + vx0*t\\ y = y0 + vy0*t - 0.5*g*t**2\\ print(json.dumps(traj))};
\begin{scope}[shift={(0.25,-3.8)}, xscale=0.107, yscale=0.05]
  \draw[black!45, line width=0.4pt, ->] (0,0) -- (28,0);
  \draw[black!45, line width=0.4pt, ->] (0,0) -- (0,19);
  \draw[ftblue, line width=1pt, domain=0:3.503, samples=60, smooth]
    plot ({7.34*\x}, {4.31 + 15.95*\x - 4.905*\x*\x});
\end{scope}
\draw[bold] (1.75,0.1) -- (1.75,-0.35);
\draw[bold] (1.75,-1.2) -- (1.75,-1.6);
\draw[bold=ftblue!80!black] (3.5,-2.7) -- (4.0,-2.7);

\draw[-{Stealth[length=2.6mm,width=2.2mm]}, line width=1.3pt, ftgreen!85!black, rounded corners=3pt]
  (8.9,-4.0) -- (8.9,-4.35) -- (-0.38,-4.35) -- (-0.38,-0.775) -- (0,-0.775);
\node[fill=white, inner sep=1.2pt, font=\sffamily\tiny, text=tzink] at (4.3,-4.35)
  {\textbf{check results go back to the agent}, which fixes its code or stops with its best attempt};

\foreach \x/\y/\c/\n in {0/1.55/ftorange/1, 4.0/-0.2/ftpurple/2, 0/-0.35/ftblue/3,
                         0/-1.6/ftblue/4, 4.0/-1.45/ftgreen/5, 8.9/-4.35/ftgreen/6}
  \node[circle, fill=\c, draw=white, line width=0.6pt, text=white, inner sep=0pt,
        minimum size=0.32cm, font=\sffamily\fontsize{6}{6}\selectfont\bfseries] at (\x,\y) {\n};
\end{tikzpicture}
\caption{How PhysAgentGym scores one real test episode, a thrown point mass.
Each rule of the task is turned once into a physics check, by a hand-written
pattern or, when none matches, by an LLM. The agent's code produces a
trajectory that every check scores, and the agent can revise its code using
the results (numbers give the order of the steps).}
\label{fig:overview}
\end{figure}

Our key idea is to let physical laws act as the verifier for a
code-writing agent. Each task gives the agent a scenario and the rules its
motion must obey. The agent writes code that simulates the scenario, and a
verifier checks the resulting trajectory against each rule, as shown in
Figure~\ref{fig:overview}.

\paragraph{Tasks.}
Each task is a tuple $\mathcal{T} = (s, \mathrm{IC}, \mathcal{S}, T^*)$, whose
scenario $s$ describes the setup in words, such as ``a point mass is
released from rest at height 12.4\,m and falls under gravity''. The initial
conditions $\mathrm{IC}$ give positions, velocities, mass, duration, and
frame rate. The standards $\mathcal{S} = \{\sigma_1, \dots, \sigma_k\}$ are
the rules the motion must obey, written in natural language, such as ``the
object follows a parabolic arc'' or ``total mechanical energy is
conserved''. The agent's output is a trajectory $T = (\mathbf{t},
\mathbf{p})$ of timestamps $\mathbf{t} \in \mathbb{R}^N$ in seconds and 2D
positions $\mathbf{p} \in \mathbb{R}^{N\times 2}$ in meters, with $y$
pointing up. Each task also has an exact solution $T^* = (\mathbf{t}^*,
\mathbf{p}^*)$, withheld from both the agent and the verifier and used only
to validate the task generator and audit the verifier.

\paragraph{Agent loop.}
The agent works in a ReAct loop with two actions: with \texttt{validate\_code}, it
executes Python in a separate process with a 60-second limit and receives a
score and a short diagnostic message for each standard. The script must
print the trajectory as JSON on its last output line. The agent is told to
use only NumPy and SciPy, with no internet or file access, and across all
7{,}146 logged code runs it imports only NumPy, SciPy, and Python's standard
\texttt{json} and \texttt{typing} modules. With \texttt{submit}, the agent ends
the episode, and its best-scoring trajectory is the final answer. Episodes
are capped at six steps, chosen from the roughly 2.2 steps per episode that
frontier models take, and more steps do not help: sweeping the cap over
$\{1, 2, 4, 6, 8\}$ for one 7B model (seed 7) leaves the aggregate at
0.939--0.944, since the model stops after about two steps on its own.

\paragraph{Verifier.}
The verifier turns each standard $\sigma$ into a check $\pi_\sigma$, which
maps a trajectory to a score in $[0,1]$ and a pass verdict. It matches the
standard's wording against hand-written patterns, tried in a fixed order,
each tied to one of 19 physics checks in our \texttt{physjudge} library.
A standard about gravity becomes a check that
the vertical acceleration is nearly constant and points down. A standard
about a parabolic arc becomes a parabola fit to the path. A standard about
energy becomes a check that the total energy $E = \tfrac12 m\|v\|^2 + mgy$
does not rise more than 5\% above its starting value, and a standard about circular motion
becomes a check that the radius stays constant. Damping needed two new checks
of 12 lines each, one for amplitude that shrinks over time and one for a body
that comes to rest.

Most checks, 11 of the 19, measure a nonnegative error $r_p(T)$, turn it
into a score $\pi_p = \exp(-r_p/\kappa_p)$, and pass when $r_p <
\tau_p$. Every such check sets $\kappa_p = \tau_p$, so passing is the
same as scoring above $e^{-1}$. The other eight score a goodness of fit
against their own threshold: the parabola check, for instance, passes when
the fit has $r^2 > 0.97$, a normalized residual below 0.07, and downward
curvature. An episode reports two numbers, the mean score $\bar\pi(T) =
\frac{1}{|\mathcal{S}|}\sum_{\sigma \in \mathcal{S}} \pi_\sigma(T)$ and the
pass rate $\rho(T)$, the fraction of standards whose check passes. When a
newly written standard matches no pattern, an LLM builds its check from the
same 19 building blocks, so it cannot run arbitrary code, and the result is
cached. If no LLM is configured, an unmatched standard raises an error rather
than receiving a silent default. All 30 distinct standards
match a pattern, so no reported number depends on this backup, and
Appendix~\ref{app:paraphrase} tests both routes on reworded standards.

\paragraph{Task suite.}
We build four subcategories with 300 training and 30 test tasks each,
covering ten regimes, or types of motion, and the generators can produce more tasks. Two are in
distribution (ID): potential-to-kinetic energy
exchange (PE-KE), with free fall and vertical and oblique throws, and Linear
Motion, with constant velocity, constant acceleration, and deceleration to
rest. Circular Motion, with a Ferris wheel and an orbit, is near out of
distribution (near OOD): it belongs to the same kinematics family as Linear Motion but
is absent from training. Damping, with underdamped and overdamped
oscillators, is far out of distribution (far OOD), a new kind of phenomenon that is
absent from training and needs the two new checks above.

\paragraph{Training data and fine-tuning.}
The training data come from 556 Claude Sonnet~4.5 rollouts on the PE-KE
and Linear Motion training tasks. The \emph{combined} filter keeps those that
pass every check with a mean score of at least 0.85, which gives 491
conversations of 1{,}571 tokens on average. The \emph{pass-only} filter, used as
an ablation, keeps every rollout with $\rho = 1$ and admits 17 more, 508 in
total. Qwen2.5-Coder-Instruct at 1.5B, 3B, and 7B is fine-tuned with QLoRA
\citep{dettmers2023qlora}, using a 4-bit base, rank 16, $\alpha = 32$, and
dropout 0.05 on all attention and MLP projections, three epochs at learning
rate $2\times 10^{-4}$ with a cosine schedule and 3\% warm-up, an effective
batch size of 16, and a 4{,}096-token context, with seeds 42 and 1 at 1.5B
and 3B, and seeds 42, 1, 7, and 123 at 7B (details in Appendix~\ref{app:impl}).

\section{Experiments}
\label{sec:results}

\begin{table}[t]
\caption{Mean verifier score $\bar{\pi}$ on the 120 test tasks, 30 per
subcategory, with episodes that produce no parseable action scored 0 and a 95\% bootstrap CI on the aggregate.
Highlighted rows are our main runs, trained with seed 42 on rollouts that
pass every check and score at least 0.85. The pass-only filter keeps every
rollout that passes all checks, and two further 7B seeds are in
Table~\ref{tab:ci}. Training on verifier-selected
rollouts lifts every model size, and the 7B model matches the frontier.}
\label{tab:main}
\centering
\footnotesize
\setlength{\tabcolsep}{4.5pt}
\begin{tabular}{lccccl}
\toprule
\rowcolor{headgrey}
& \multicolumn{2}{c}{In distribution} & Near OOD & Far OOD & \\
\cmidrule(lr){2-3}\cmidrule(lr){4-4}\cmidrule(lr){5-5}
\rowcolor{headgrey}
Model & PE-KE & Linear & Circular & Damping & Aggregate [95\% CI] \\
\midrule
\multicolumn{6}{l}{\textit{Frontier models}} \\
\cdashline{1-6}[1pt/1.5pt]\addlinespace[2.5pt]
Claude Sonnet 4.5          & 0.959 & 0.971 & 0.911 & 0.935 & 0.944 [0.930, 0.957] \\
GPT-5                      & 0.959 & 0.970 & 0.885 & 0.935 & 0.937 [0.916, 0.955] \\
GPT-5, high reasoning      & 0.959 & 0.970 & 0.911 & 0.935 & 0.944 [0.931, 0.957] \\
Claude Opus 4.8            & 0.959 & 0.970 & 0.911 & 0.935 & 0.944 [0.931, 0.957] \\
\midrule
\multicolumn{6}{l}{\textit{Qwen2.5-Coder-Instruct, zero-shot}} \\
\cdashline{1-6}[1pt/1.5pt]\addlinespace[2.5pt]
1.5B                       & 0.000 & 0.000 & 0.000 & 0.000 & 0.000 [0.000, 0.000] \\
3B                         & 0.000 & 0.000 & 0.045 & 0.000 & 0.011 [0.000, 0.028] \\
7B                         & 0.536 & 0.904 & 0.791 & 0.440 & 0.668 [0.589, 0.745] \\
\midrule
\multicolumn{6}{l}{\textit{Our recipe with a second training seed or the pass-only filter}} \\
\cdashline{1-6}[1pt/1.5pt]\addlinespace[2.5pt]
1.5B, seed 1               & 0.922 & 0.915 & 0.745 & 0.083 & 0.666 [0.589, 0.741] \\
1.5B, pass-only filter     & 0.671 & 0.815 & 0.741 & 0.074 & 0.575 [0.491, 0.653] \\
3B, seed 1                 & 0.959 & 0.971 & 0.891 & 0.761 & 0.895 [0.865, 0.922] \\
3B, pass-only filter       & 0.915 & 0.971 & 0.881 & 0.750 & 0.879 [0.842, 0.912] \\
7B, seed 1                 & 0.930 & 0.971 & 0.919 & 0.935 & 0.939 [0.924, 0.953] \\
7B, pass-only filter       & 0.945 & 0.971 & 0.911 & 0.935 & 0.941 [0.926, 0.954] \\
\midrule
\multicolumn{6}{l}{\textit{Qwen2.5-Coder-Instruct trained on verifier-selected rollouts, main runs (ours)}} \\
\cdashline{1-6}[1pt/1.5pt]\addlinespace[2.5pt]
\rowcolor{rgreen!12}
1.5B                       & 0.928 & 0.871 & 0.814 & 0.197 & 0.702 [0.629, 0.778] \\
\rowcolor{rgreen!12}
3B                         & 0.902 & 0.971 & 0.911 & 0.769 & 0.888 [0.858, 0.916] \\
\rowcolor{rgreen!12}
7B                         & 0.959 & 0.971 & 0.911 & 0.927 & 0.942 [0.928, 0.956] \\
\bottomrule
\end{tabular}
\end{table}

Our experiments address four questions: whether the verifier's signal
trains small models and how close they come to the frontier
(\S\ref{sec:main}); whether the verifier is correct when audited against
withheld ground truth (\S\ref{sec:validity}); how much model scale and the
training-data filter matter (\S\ref{sec:main}, \S\ref{sec:ablation}); and
whether harder tasks leave
room above the frontier models' scores (\S\ref{sec:harder}).

\paragraph{Setup.}
Every condition is evaluated on the same 120 test tasks, 30 per
subcategory. An episode in which the model never emits
a parseable JSON action, after three retries per step, scores zero, since
producing a valid action is part of the task. \emph{Aggregate} is the mean over
all 120 episodes, which equals the mean of the four subcategory cells.
Intervals are 95\% percentile-bootstrap CIs over episodes with 5{,}000
resamples, and paired comparisons bootstrap per-task differences over the
120 shared tasks with 10{,}000 resamples.

\paragraph{Baselines.}
The baselines are four frontier configurations: Claude Sonnet~4.5, GPT-5
in two settings (Table~\ref{tab:main}), and Claude Opus~4.8. The untrained
Qwen2.5-Coder-Instruct models at each size are evaluated under the identical
loop, and the pass-only filter serves as an ablation of the training-data
filter.

\subsection{Training on verifier-selected rollouts}
\label{sec:main}

\begin{figure}[t]
\centering
\includegraphics[width=\linewidth]{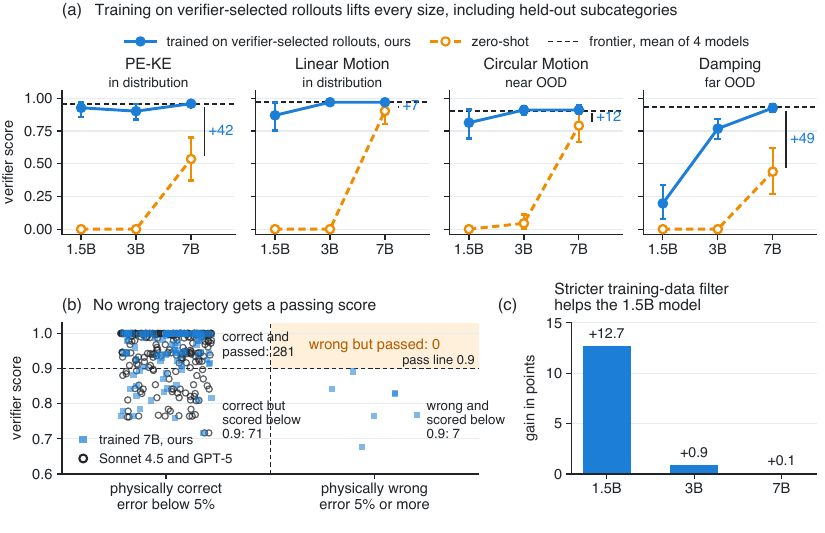}
\caption{Training signal, verifier audit, and training-data filter.
(a)~Mean score by model size on each subcategory with 95\% bootstrap CIs.
The dashed line is the mean of the four frontier models, and the blue number
is the 7B gain over zero-shot in points. (b)~Verifier score of every test
episode of Claude Sonnet~4.5, GPT-5, and our 7B model (359 episodes), split
by whether the trajectory is within 5\% of the exact solution. (c)~Aggregate
gain from the combined training-data filter over the pass-only filter.}
\label{fig:scale}
\end{figure}

\paragraph{Training lifts every model size.}
Untrained Qwen2.5-Coder under the identical loop scores 0.000, 0.011, and
0.668 at 1.5B, 3B, and 7B (Table~\ref{tab:main}, Figure~\ref{fig:scale}).
The two smaller models mostly do not follow the agent loop: they send
malformed actions or never submit a trajectory. Fine-tuning on the 491
verifier-selected conversations lifts them to 0.702, 0.888, and 0.942, gains of
70.2, 87.7, and 27.4 points, without human labels, unit tests, or a reward
model. At 7B it gains 48.7 points on Damping, from 0.440 to 0.927, even
though Damping is absent from training.

\paragraph{The 7B model matches the frontier.}
The 7B model scores 0.942, against 0.944 for Claude Sonnet~4.5 and 0.937 for
GPT-5 (Table~\ref{tab:main}). On the same 120 tasks, its scores differ from
Sonnet's by 0.002 on average, a difference that is not statistically
significant, and an
equivalence test shows the two agree to within 0.01. Against GPT-5 they
agree to within 0.02, and Appendix~\ref{app:ci} gives the tests. Across four 7B training seeds the aggregate ranges
from 0.918 to 0.942, and the differences come mostly from far-OOD
Damping, which \S\ref{sec:regimes} traces to a single error type.

\paragraph{Training is reliable from 3B up.}
At 1.5B, the two training seeds differ by 3.6 points (0.702 vs.\ 0.666),
mostly on Damping, where the 1.5B models produce a parseable action in only
3 to 20 of the 30 episodes. The 3B and 7B models produce one in at least 119
of 120 episodes, and the two 3B seeds differ by 0.7 points.

\paragraph{Frontier models match the exact solution's score.}
GPT-5 at high reasoning effort and Claude Opus~4.8 both score 0.944,
matching Sonnet~4.5 in every subcategory except Linear Motion, 0.970
against 0.971, with a parseable action in every episode, whereas GPT-5's lower 0.937
comes from one unparseable Circular Motion episode. The stronger
configurations score no higher than Sonnet~4.5 because of the
scoring itself: some checks mark
down even correct trajectories, so the exact textbook solution scores 0.944
on average (Figure~\ref{fig:overview}), and
the audit below shows that every frontier episode below 0.9 is physically
correct. The current subcategories therefore cannot
tell frontier models apart, but they remain useful below that score, where
trained small models range from 0.575 to 0.942.

\subsection{Is the verifier correct? An audit against withheld ground truth}
\label{sec:validity}

Two frontier models agreeing with each other shows that the verifier is
consistent, not that it is correct. We therefore audit it directly against
the exact solutions, which neither the agent nor the verifier ever sees.
For the 359 test episodes of Claude Sonnet~4.5, GPT-5, and our 7B model
that contain a parseable action (one GPT-5 episode does not), we re-ran the best-scoring code, aligned its trajectory with the exact
solution in time, and called an episode physically correct if its relative
error is below 5\% and it covers at least 95\% of the solution's duration.
The same
audit on GPT-5 with high reasoning and Claude Opus~4.8 finds all 240 of
their episodes physically correct.

No wrong trajectory receives a high score: all 281 episodes that score at
least 0.9 are physically correct, 94 from Sonnet, 94 from GPT-5, and 93 from
the 7B model, as Figure~\ref{fig:scale}b shows. The two groups are far
apart: every correct trajectory lies within 0.12\% of the exact solution,
and every wrong one lies at least 70\% away.

Low scores do not always mean wrong physics: all 51
Sonnet~4.5 and GPT-5 episodes that score below 0.9 are still correct. Of the 27 such
episodes from the 7B model, 7 are wrong, and all 7 score below
0.9, but in only one does the error itself lower a check's score, an
overdamped trajectory that drifts sideways and does not pass the
come-to-rest check. The other
six are Ferris-wheel circles with the right radius and speed but a center
displaced by about one radius, because the model ignored the stated
starting position. No check tests the starting state, so these circles
score 0.76 to 0.89, within the 0.76 to 0.94 range of correct Ferris-wheel
trajectories, and they fall below 0.9 only because the smoothness check
marks down every Ferris-wheel trajectory. So on the Ferris wheel, the wrong
circles stay below 0.9 because the tolerance is strict, not because a check
detects the error, and catching them needs a check on the starting state.

The low scores on correct trajectories are the verifier's doing, not the
models'. In these 51 episodes, the rules that score below
0.9 are almost all about smoothness or damping. The rule that the motion is
smooth, without abrupt jumps or changes in velocity, scores low in 33
episodes, 25 on the Ferris wheel and 8 under constant acceleration, because
velocities estimated from differences between nearby samples look abrupt
even on a correct trajectory. The amplitude-decay and come-to-rest rules
account for all 16 Damping cases, and the other 2, both vertical throws,
are marked down by the gravity and energy rules.
These tolerances, not the agents, cap scores near 0.94, and they are the
first part of the verifier to improve. Agreement among frontier models also
holds task by task, with a correlation of 0.79 between Sonnet and GPT-5 over
the 120 tasks, so it remains useful as secondary evidence.

\subsection{Filtering training data by score}
\label{sec:ablation}

Choosing training data by score helps the 1.5B model and makes no
measurable difference at 3B and 7B. The combined filter keeps rollouts that
pass every check and score at least 0.85, whereas the pass-only filter keeps
every rollout that passes all checks, which adds 17 rollouts that score
below 0.85. At 1.5B, the combined filter raises the aggregate from 0.575 to
0.702, a gain of 12.7 points, and is higher on all four subcategories,
including Damping, at 0.197 against 0.074 (Table~\ref{tab:main},
Figure~\ref{fig:scale}c). At 3B and 7B the gains, 0.9 and 0.1 points, are
not statistically significant (Appendix~\ref{app:ci}).

\subsection{Scores by type of motion}
\label{sec:regimes}

\begin{table}[t]
\caption{Mean verifier score per type of motion (regime), with episodes that produce
no parseable action scored 0. Each regime has 9 to 16 of the 120 test tasks. Highlighted rows are our main
runs, the same models as in Table~\ref{tab:main}, and overdamped decay
separates the model sizes most.}
\label{tab:per-regime}
\centering
\footnotesize
\setlength{\tabcolsep}{3.2pt}
\begin{tabular}{lcccccccccc}
\toprule
\rowcolor{headgrey}
& \multicolumn{3}{c}{PE-KE (ID)} & \multicolumn{3}{c}{Linear (ID)} & \multicolumn{2}{c}{Circular (near OOD)} & \multicolumn{2}{c}{Damping (far OOD)} \\
\cmidrule(lr){2-4}\cmidrule(lr){5-7}\cmidrule(lr){8-9}\cmidrule(lr){10-11}
\rowcolor{headgrey}
& \shortstack{Free\\fall} & \shortstack{Vertical\\throw} & \shortstack{Oblique\\throw}
& \shortstack{Constant\\velocity} & \shortstack{Constant\\accel.} & \shortstack{Decel.\\to rest}
& \shortstack{Ferris\\wheel} & \shortstack{\\Orbit} & \shortstack{Under-\\damped} & \shortstack{Over-\\damped} \\
\midrule
\multicolumn{11}{l}{\textit{Frontier models}} \\
\cdashline{1-11}[1pt/1.5pt]\addlinespace[2.5pt]
Claude Sonnet 4.5 & 1.00 & 0.93 & 0.94 & 1.00 & 0.90 & 1.00 & 0.82 & 1.00 & 0.91 & 0.96 \\
GPT-5             & 1.00 & 0.93 & 0.94 & 1.00 & 0.90 & 1.00 & 0.77 & 1.00 & 0.91 & 0.96 \\
\midrule
\multicolumn{11}{l}{\textit{Qwen2.5-Coder-Instruct, zero-shot}} \\
\cdashline{1-11}[1pt/1.5pt]\addlinespace[2.5pt]
7B                & 0.27 & 0.62 & 0.76 & 0.91 & 0.90 & 0.90 & 0.58 & 1.00 & 0.76 & 0.07 \\
\midrule
\multicolumn{11}{l}{\textit{Qwen2.5-Coder-Instruct trained on verifier-selected rollouts (ours)}} \\
\cdashline{1-11}[1pt/1.5pt]\addlinespace[2.5pt]
\rowcolor{rgreen!12}
1.5B              & 1.00 & 0.93 & 0.85 & 1.00 & 0.90 & 0.70 & 0.63 & 1.00 & 0.27 & 0.11 \\
\rowcolor{rgreen!12}
3B                & 0.84 & 0.93 & 0.94 & 1.00 & 0.90 & 1.00 & 0.82 & 1.00 & 0.91 & 0.60 \\
\rowcolor{rgreen!12}
7B                & 1.00 & 0.93 & 0.94 & 1.00 & 0.90 & 1.00 & 0.82 & 1.00 & 0.91 & 0.94 \\
\bottomrule
\end{tabular}
\end{table}

Table~\ref{tab:per-regime} breaks the scores down by type of motion. To tell
model errors apart from strict scoring, we re-ran every Damping episode that
scored below 0.9 and compared it with the exact solution.

Free fall, constant velocity, and deceleration to rest reach 1.00 for every
frontier model and the trained 7B. The untrained 7B scores 0.27 on free
fall, because in 8 of 11 episodes none of its code produces a valid
trajectory.

The 3B model matches the frontier on the underdamped oscillator, at 0.91,
and all six of its episodes there below 0.9 are physically correct. It
scores 0.60 on overdamped decay, because in 12 of 14 episodes (11 for
its second seed) it moves the body sideways, and all 12 score at most 0.75.
In 4 it writes the correct
height $y(t) = y_0 e^{-\gamma t}$ but sets the horizontal position to the
time $t$, and in 8 it puts the motion along $x$ and leaves the height at 0. The main 7B model makes this error once
in 14 overdamped episodes. The seed-123 model makes it 8 times, always with
$x = t$, and also writes a wrong height in 8 underdamped episodes, which
explains its 0.830 on Damping. The gain from 3B to 7B on Damping, from 0.769
to 0.927, therefore comes from keeping the motion vertical on overdamped
decay. Both models write the underdamped solution
$A e^{-\gamma t}\cos(\omega t)$ given in the scenario text correctly.

\subsection{Harder composite subcategories}
\label{sec:harder}

\begin{table}[t]
\caption{Composite subcategories, 30 test tasks each. Left: the verifier's
score on answers whose correctness we know, namely the exact solution, a
numerical solution from SciPy's standard solver at default settings with its
largest error in parentheses, and wrong-physics answers that drop or distort
one term. Right: frontier models. The verifier separates correct from
wrong physics, and frontier models solve these tasks too.}
\label{tab:harder}
\centering
\footnotesize
\setlength{\tabcolsep}{3pt}
\begin{tabular}{lcclcc}
\toprule
\rowcolor{headgrey}
& \multicolumn{3}{c}{Verifier score on known answers} & \multicolumn{2}{c}{Frontier models} \\
\cmidrule(lr){2-4}\cmidrule(lr){5-6}
\rowcolor{headgrey}
Subcategory & Exact solution & Numerical solver & Wrong physics & Sonnet~4.5 & Opus~4.8 \\
\midrule
Drag    & 0.997 & 0.972 (0.02\%) & no drag 0.584                  & 0.993 & 0.997 \\
Kepler  & 0.998 & 0.868 (8.7\%)  & Euler 0.673, circle 0.750      & 0.998 & 0.998 \\
Driven  & 0.989 & 0.954 (0.4\%)  & steady only 0.662, undamped 0.369 & 0.980 & 0.989 \\
Coupled & 0.996 & 0.961 (1.3\%)  & uncoupled 0.271, Euler 0.386   & 0.989 & 0.996 \\
\midrule
Aggregate & & & & 0.990 & 0.995 \\
\bottomrule
\end{tabular}
\end{table}

To test whether harder tasks leave room above the frontier models' scores,
we built four
composite subcategories, each with two regimes, 300 train and 30 test
instances: projectile motion with quadratic drag, two-body Kepler orbits
started at perihelion, a driven damped oscillator started from rest, and two
masses coupled by three springs. Unlike the original Damping scenarios,
these state only the physical constants and the initial state, not the
solution, so the agent must set up and solve the dynamics. Drag has no
closed form, eccentric orbits punish inaccurate integration, and the driven
response combines a transient with a phase-lagged steady state. Eleven new
checks test laws of motion rather than trajectory shape: Newton's
second law with the stated constants, conserved quantities (areal velocity,
vis-viva energy, total energy of the coupled system), terminal speed,
steady-state amplitude and phase lag, normal-mode content, and the stated
initial state. As with $g$ in the original tasks, the constants appear in the
standard text, and no reference trajectory is consulted. None of the 30
original standards matches the wording patterns of the new checks, so adding
them leaves every score in Tables~\ref{tab:main}--\ref{tab:per-regime}
unchanged.

On these tasks the exact solution scores 0.989 to 0.998, against about 0.94
on the original four, so a correct answer now earns nearly the full score.
Every wrong solution we constructed, such as one that ignores drag or uses
a crude integrator, scores 0.76 or less (Table~\ref{tab:harder}). Because the new checks test Newton's
second law directly, a circular orbit at the wrong speed now scores 0.75.
Frontier models solve these tasks too: Sonnet~4.5 scores 0.990
[0.987, 0.993] and Opus~4.8 scores 0.995 [0.994, 0.996], with about two steps
per episode and no unparseable actions. Re-executing all 240 submissions
against the withheld exact solutions finds every
one physically correct, and the verifier scored all of them at least 0.9. On
Kepler, both models beat the solver at default settings (0.998 vs.\ 0.868):
all 60 of their Kepler programs set the solver tolerance themselves. With a higher
top score, the gap between the two models becomes measurable: Opus leads by
$+0.005$ [$+0.003$, $+0.007$] in a paired bootstrap over the 120 tasks, whereas
on the original subcategories the two agree to within 0.001 in every cell. The gap is still
small, so composition of known laws is not yet hard for frontier models.
Separating them further may need phenomena that cannot be reduced to a
textbook equation solved with SciPy's standard solver, and evaluating trained
small models on the composite tasks is future work.

\section{Discussion}
\label{sec:discussion}

Our results suggest two reasons the signal works: first, the continuous
score selects training data more sharply than the pass verdict, which helped
the 1.5B model, and second, the fine-tuning targets are whole
episodes, with code, verifier feedback, revisions, and the final
submission, so the trained model learns the agent loop along with the
physics.

\begin{table}[t]
\caption{Which kinds of physics the method can check. It works when each
rule is an exact, computable property of the agent's trajectory.}
\label{tab:scope}
\centering
\footnotesize
\setlength{\tabcolsep}{4pt}
\begin{tabular}{p{0.3\linewidth}p{0.1\linewidth}p{0.52\linewidth}}
\toprule
\rowcolor{headgrey}
Kind of physics & Works? & Why \\
\midrule
Single-body motion with a textbook formula, e.g.\ falls, throws, circles & \cmark\ yes & Each rule, such as constant gravity or conserved energy, is an exact check on the trajectory. \\
Several forces solved numerically, e.g.\ drag, orbits, coupled springs & \cmark\ yes & Checks test Newton's second law and conserved quantities directly. \\
Chaotic motion, e.g.\ a double pendulum & \xmark\ no & Tiny differences grow fast, so a law cannot judge a single trajectory. \\
Collisions and contact, e.g.\ bouncing or stacking & \xmark\ no & Sudden events have no simple formula to check against. \\
Random processes, e.g.\ diffusion & \xmark\ no & Laws predict only averages, not a single sample. \\
Turbulence, or rules about appearance & \xmark\ no & There is no checkable formula, or the rule is not about physics. \\
\bottomrule
\end{tabular}
\end{table}

The aim of training is to show that physical laws can choose the training
data, so that with no human labels, unit tests, or reward model a 7B open
model reaches the frontier score and keeps it on Damping, a phenomenon
absent from training. The 7B model ties with Sonnet~4.5 rather than
surpassing it, because it learns from Sonnet's rollouts and because even the
exact solution scores only about 0.94 on these tasks. Supervised
fine-tuning is also only one way to use the signal, and since the gym's
generators can produce new tasks, the same verifier could drive
reinforcement-learning post-training, in which the model learns from its own scored rollouts
instead of Sonnet~4.5's.

Within the boundary that Table~\ref{tab:scope} marks, new checks are needed
for each new phenomenon, not for each new task. The same idea could extend beyond mechanics wherever a law
can check an agent's output, for example atom conservation in chemistry,
Parseval's identity in signal processing, or mass and momentum balance in
one-dimensional fluid flow, which remain untested.

\section{Conclusion}
\label{sec:conclusion}

We introduced PhysAgentGym, an agentic code-execution gym in which
closed-form physical laws, compiled from natural-language standards into
checks on an agent's emitted trajectory, serve as automatic,
annotation-free verifiers. With no human labels, unit tests, or reward
model, the signal lifts Qwen2.5-Coder at 1.5B, 3B, and 7B and brings the
7B model to statistical parity with Claude Sonnet~4.5, and to within 0.008
of it on held-out Damping. For the frontier models and the main 7B
model, every audited test episode that scores at least 0.9 is physically
correct. In our setup, reliable training needs at least 3B parameters,
and filtering
training data by score, not only by whether every check passes, helps the 1.5B model. Beyond the main subcategories, composite tasks with drag,
orbits, and driven and coupled oscillators let an exact solution score
about 0.99 and show that the verifier separates correct from wrong physics
on harder dynamics. These results highlight physical laws as a free
source of verification for training code-reasoning agents, with phenomena
beyond textbook equations and reinforcement-learning post-training as the
next steps.

\paragraph{Limitations.}
\label{sec:limitations}
The four main subcategories do not separate frontier models, so they measure
small-model training rather than frontier ability. All tasks are classical
mechanics of one or two point masses, and with 30 test tasks per
subcategory, single-subcategory intervals can be 0.35 wide. Verification is
annotation-free rather than label-free, since each task carries authored
rules and an exact solution. The audit covers the frontier runs and the main
7B model. In the other trained runs, 21 of the 794 trajectories that score
at least 0.9 (under 3\%) differ from the exact solution, as do 13 of 68 for
the untrained 7B model. A body that never moves passes the circle checks,
and no check tests the starting state or, in some regimes, the speed.
Rewording a rule can change its check, each new phenomenon needs
hand-written checks, and chaotic, contact-rich, random, and turbulent
systems are out of scope. Finally, training at 1.5B is unreliable, and the
training data come from a single model.

\begin{ack}
This research was supported by the Lambda Research Grant program, which
provided cloud GPU compute, and in part by research cyberinfrastructure
resources and services from the Partnership for an Advanced Computing
Environment (PACE) at the Georgia Institute of Technology, Atlanta, Georgia,
USA. The author has no competing interests.
\end{ack}

\bibliographystyle{plainnat}
\bibliography{refs}

\appendix
\section{Implementation details}
\label{app:impl}

\paragraph{Prompts.}
The system prompt, used verbatim for every model, is:

\begin{lstlisting}
You are a physics-coding agent solving simulation tasks. Each turn you must
respond with a single JSON object describing one action.

Output format (strict -- no prose outside the JSON, no markdown fence around it):
{"action": "<name>", "params": {<args>}}

Available actions:
  - validate_code   params: {"code": "<full python script as a string>"}
      Runs your script in a fresh Python subprocess. The script MUST print one
      JSON line at the end of stdout describing the trajectory.
  - submit          params: {}
      End the episode. The best-scoring trajectory so far is taken as your
      final answer.

Trajectory output schema (printed by your script's last line of stdout):
  {"t": [t0, t1, ...], "pos": [[x0,y0], [x1,y1], ...], "object_id": "<str>", "fps": <float>}
  - t: N monotonically-increasing seconds
  - pos: N x 2 list, METERS, y is up (physical convention, not pixel-down)
  - confidence (optional): N values in [0,1]; defaults to 1.0

Rules:
  - You can only import numpy and scipy.
  - No network, no filesystem.
  - The verifier scores your trajectory with closed-form physics checks
    (gravity, energy, parabolic fit, apex, etc). It will tell you which
    assertions passed and their per-assertion scores so you can revise.
  - When pass_rate is 1.0 and mean_score is high, call submit.

Think briefly, then emit the JSON.
\end{lstlisting}

\noindent The user message gives the scenario and the initial conditions
as JSON (``use these exactly''), followed by ``Emit your first action.''
Appendix~\ref{app:worked} shows a complete episode.

\paragraph{Sandbox.}
Each \texttt{validate\_code} call runs in a fresh subprocess with a
60-second wall-clock timeout. Network access and imports beyond NumPy and
SciPy are forbidden by the system prompt rather than blocked by the
sandbox. The trajectory parser requires at least three samples, a step
whose response is not a parseable JSON action is retried up to three
times, and an episode with no parseable action scores zero.

\paragraph{Training and serving.}
We use TRL's \texttt{SFTTrainer} \citep{vonwerra2022trl} with
\texttt{transformers}, \texttt{peft}, and \texttt{bitsandbytes} NF4
quantization (per-device batch size 2, gradient accumulation 8). Trained
and zero-shot models are served with Hugging Face \texttt{transformers} at
temperature 0.2. The main experiments train and evaluate the open models on
one 48\,GB NVIDIA L40S GPU per run.

\section{Worked example}
\label{app:worked}

\paragraph{Claude Sonnet~4.5, PE-KE oblique throw (test task 1).}
\emph{Scenario}: ``A point mass is launched from height 4.31\,m with initial
velocity (7.34, 15.95)\,m/s under gravity (g = 9.81, no drag). It traces a
parabolic arc to a clear peak and then descends. Simulate until it returns
to ground level and emit the trajectory.'' The initial conditions are
\texttt{x0=0, y0=4.308, vx0=7.341, vy0=15.954, g=9.81, duration\_s=3.503,
fps=60, mass\_kg=1}. Pattern matching compiles the four standards to
\texttt{parabolic\_fit} (``parabolic trajectory''), \texttt{gravity\_like}
(``gravity-like''), \texttt{apex\_detection} (``apex (rise then fall)''),
and \texttt{energy\_non\_increasing} (``energy non-increasing''). Step 1
is \texttt{validate\_code} with the exact kinematic solution:\par
\noindent\begin{minipage}{\linewidth}
\begin{lstlisting}[language=Python]
t = np.arange(0, duration_s + dt/2, dt)        # dt = 1/fps
x = x0 + vx0 * t
y = y0 + vy0 * t - 0.5 * g * t**2
print(json.dumps({"t": t.tolist(), "pos": np.column_stack([x, y]).tolist(),
                  "object_id": "projectile", "fps": fps}))
\end{lstlisting}
\end{minipage}
The verifier returns \texttt{parabolic\_fit} 1.000 ($r^2 = 1.0$),
\texttt{gravity\_like} 0.897 (mean acceleration $-9.74$, relative s.d.\
0.054 from finite differencing), \texttt{apex\_detection} 1.000, and
\texttt{energy\_non\_increasing} 0.875 (maximum relative energy gain
0.0067). The episode scores $\bar\pi = 0.943$ with pass rate 1.0, so in step 2
the agent notes that all four checks pass and calls \texttt{submit}. The
trajectory matches the exact solution, so this score is the highest a
correct answer reaches in practice, not a sign of an imperfect answer.

\section{Compiler paraphrase robustness}
\label{app:paraphrase}

We asked an LLM for five paraphrases of each of the 30 distinct standards,
worded as a different benchmark author might write them, and recompiled all
150 with the pattern-based compiler: 54 (36\%) matched the same pattern as
the original, 22 (15\%) matched a different pattern, and 74 (49\%) matched
no pattern and go to the LLM compiler. A different pattern is the dangerous
case, because it compiles silently into a
plausible but different check. Most of the 22 cases are paraphrases of the
apex standard (8 cases, e.g.\ ``it ascends to a well-defined high point
before descending'' compiles to \texttt{monotonic} upward instead of
\texttt{apex\_detection}), of ``elevation unchanged'' (4 cases, e.g.\
``vertical position remains fixed'' compiles to \emph{vertical}
straight-line motion, nearly the opposite constraint), and of a satellite's
constant speed (3 cases, compiled to \texttt{circular\_motion}). One of the 22 is a differently
named but equivalent gravity pattern. No reported number is affected,
since all 30 original standards match a pattern. The study shows that new
standards should be checked after compilation, and that the hybrid path,
patterns first and the LLM as backup, matters as soon as standards are
authored by others.

\paragraph{Are the compiled checks correct?} A pattern match does
not guarantee a correct check, so we also tested what each compiled check
does. Every paraphrase was compiled three ways: patterns only, hybrid
(patterns, then the LLM compiler, which uses Claude Sonnet and builds checks from the same
19 building blocks), and LLM only. A compiled check is \emph{equivalent} to
the original if it gives the same pass verdict as the original standard's
check on all 30 reference trajectories, the exact solutions of three test
tasks from each of the ten regimes. The patterns-only compiler yields 55 equivalent checks
out of 150, and hybrid compilation yields 111. Of the 74 paraphrases that
reach the LLM, 56 compile to an equivalent check. Most of the other 18 add
an extra check to the right one, so they are stricter than the original
rather than different, and 13 of them still pass their own task's exact
solution. LLM-only compilation is worse where the patterns apply, reproducing
the original check for 34 of the 54 paraphrases that match the original
pattern and for 21 of the 30 original standards, so trying patterns first
is the better order. The weak point is the 22 wrong-pattern cases, which the
hybrid compiler keeps because the pattern matches first. An authoring-time
cross-check catches them: compile each standard by pattern and by LLM, and
flag it for review when the two disagree on any reference trajectory. This
flags 20 of the 22 wrong-pattern cases and 20 of the 54 correct pattern
matches.

\section{Statistical tests and confidence intervals}
\label{app:ci}

\paragraph{Paired tests.} All tests bootstrap per-task differences over the
120 shared tasks with 10{,}000 resamples. The 7B model minus Sonnet~4.5 is
$-0.002$, with 95\% CI $[-0.006, +0.000]$ and $p \approx 0.63$, and the 7B
model minus GPT-5 is $+0.005$, with $[-0.006, +0.020]$ and $p \approx 0.49$.
A non-significant difference does not by itself establish a match, so we
also run a two one-sided equivalence test (TOST, $\alpha = 0.05$) using the
90\% paired bootstrap CI. Against Sonnet it is $[-0.006, +0.000]$, inside a
$\pm 0.01$ margin, and against GPT-5 it is $[-0.004, +0.018]$, inside
$\pm 0.02$ but not $\pm 0.01$. The combined training-data filter minus the
pass-only filter is $+0.127$ at 1.5B, with $[+0.057, +0.200]$ and
$p < 0.001$, $+0.009$ at 3B, with $[-0.020, +0.041]$ and $p \approx 0.56$,
and $+0.001$ at 7B, with $[-0.005, +0.008]$ and $p \approx 0.77$.

\paragraph{Seed variation.} Across four 7B training seeds the
in-distribution cells agree within 0.03, with Linear Motion at 0.971 for
every seed, and Circular within 0.008. The aggregates are 0.942, 0.939,
0.940, and 0.918, with mean 0.935 and standard deviation 0.011, and Damping
is 0.927, 0.935, 0.919, and 0.830. Three inference seeds on one adapter give
$0.937 \pm 0.003$, and Table~\ref{tab:ci} lists every run with per-cell CIs.

\begin{table}[h]
\caption{Per-cell means with 95\% bootstrap CIs from 5{,}000 resamples
over each cell's 30 episodes, with episodes that produce no parseable action scored 0.}
\label{tab:ci}
\centering
\footnotesize
\begin{tabular}{lcccc}
\toprule
\rowcolor{headgrey}
Condition & PE-KE & Linear & Circular & Damping \\
\midrule
Sonnet 4.5 & 0.959 [0.95, 0.97] & 0.971 [0.95, 0.99] & 0.911 [0.88, 0.94] & 0.935 [0.91, 0.96] \\
GPT-5 & 0.959 [0.95, 0.97] & 0.970 [0.95, 0.99] & 0.885 [0.81, 0.94] & 0.935 [0.91, 0.96] \\
GPT-5 (high) & 0.959 [0.95, 0.97] & 0.970 [0.95, 0.99] & 0.911 [0.88, 0.95] & 0.935 [0.91, 0.96] \\
Opus 4.8 & 0.959 [0.95, 0.97] & 0.970 [0.95, 0.99] & 0.911 [0.88, 0.94] & 0.935 [0.91, 0.96] \\
1.5B zero-shot & 0.000 [0.00, 0.00] & 0.000 [0.00, 0.00] & 0.000 [0.00, 0.00] & 0.000 [0.00, 0.00] \\
3B zero-shot & 0.000 [0.00, 0.00] & 0.000 [0.00, 0.00] & 0.045 [0.00, 0.11] & 0.000 [0.00, 0.00] \\
7B zero-shot & 0.536 [0.37, 0.70] & 0.904 [0.81, 0.98] & 0.791 [0.67, 0.90] & 0.440 [0.27, 0.62] \\
1.5B, seed 42 & 0.928 [0.86, 0.97] & 0.871 [0.75, 0.97] & 0.814 [0.70, 0.92] & 0.197 [0.08, 0.33] \\
1.5B, seed 1 & 0.922 [0.86, 0.96] & 0.915 [0.84, 0.97] & 0.745 [0.60, 0.87] & 0.083 [0.00, 0.18] \\
1.5B, pass-only & 0.671 [0.52, 0.81] & 0.815 [0.69, 0.92] & 0.741 [0.60, 0.87] & 0.074 [0.00, 0.17] \\
3B, seed 42 & 0.902 [0.84, 0.95] & 0.971 [0.95, 0.99] & 0.911 [0.88, 0.94] & 0.769 [0.69, 0.84] \\
3B, seed 1 & 0.959 [0.95, 0.97] & 0.971 [0.95, 0.99] & 0.891 [0.81, 0.95] & 0.761 [0.69, 0.83] \\
3B, pass-only & 0.915 [0.84, 0.96] & 0.971 [0.95, 0.99] & 0.881 [0.80, 0.94] & 0.750 [0.66, 0.83] \\
7B, seed 42 & 0.959 [0.95, 0.97] & 0.971 [0.95, 0.99] & 0.911 [0.88, 0.95] & 0.927 [0.89, 0.96] \\
7B, seed 1 & 0.930 [0.89, 0.96] & 0.971 [0.95, 0.99] & 0.919 [0.89, 0.95] & 0.935 [0.91, 0.96] \\
7B, seed 7 & 0.959 [0.95, 0.97] & 0.971 [0.95, 0.99] & 0.911 [0.88, 0.94] & 0.919 [0.88, 0.95] \\
7B, seed 123 & 0.960 [0.95, 0.97] & 0.971 [0.95, 0.99] & 0.911 [0.88, 0.95] & 0.830 [0.78, 0.88] \\
7B, pass-only & 0.945 [0.92, 0.97] & 0.971 [0.95, 0.99] & 0.911 [0.88, 0.95] & 0.935 [0.91, 0.96] \\
\bottomrule
\end{tabular}
\end{table}

\section{Reproducibility}
\label{app:repro}

The code, task instances, evaluation logs, and the scripts that regenerate
every table and figure are released at \repourl.

\paragraph{Released checkpoints.}
The adapters released on Hugging Face were retrained with the same code,
data, and seed, and their aggregates are within 0.01 of
Table~\ref{tab:main} (Table~\ref{tab:released}).

\begin{table}[h]
\caption{Released retrained adapters on the 120 test tasks, with episodes that
produce no parseable action scored 0 and a 95\% bootstrap CI on the aggregate, and the last column repeats
the original run from Table~\ref{tab:main}.}
\label{tab:released}
\centering
\footnotesize
\setlength{\tabcolsep}{4.5pt}
\begin{tabular}{lcccccc}
\toprule
\rowcolor{headgrey}
Model & PE-KE & Linear & Circular & Damping & Aggregate [95\% CI] & Original \\
\midrule
1.5B & 0.867 & 0.893 & 0.867 & 0.215 & 0.711 [0.638, 0.782] & 0.702 \\
3B   & 0.960 & 0.971 & 0.911 & 0.736 & 0.894 [0.863, 0.922] & 0.888 \\
7B   & 0.941 & 0.971 & 0.911 & 0.920 & 0.936 [0.919, 0.950] & 0.942 \\
\bottomrule
\end{tabular}
\end{table}

\end{document}